\pdfoutput=1
\documentclass[10pt,twocolumn]{article}
\usepackage[margin=0.75in,columnsep=0.25in]{geometry}
\usepackage[T1]{fontenc}
\usepackage{times}
\usepackage{microtype}
\usepackage{graphicx}
\usepackage{booktabs}
\usepackage{amsmath}
\usepackage[numbers,sort&compress]{natbib}
\usepackage[font=small,labelfont=bf]{caption}
\usepackage{titlesec}
\usepackage[hidelinks]{hyperref}
\hypersetup{pdftitle={Beyond Availability: Delivery and Near-Real-Time Highlights in Multi-Camera Youth Sports Streaming},pdfauthor={Sai Varun Kodathala, Prashanth Pollishetty, Jaylen Cargill, Derek Burgess}}
\titlespacing*{\section}{0pt}{1.6ex plus .4ex}{0.7ex}
\titlespacing*{\subsection}{0pt}{1.1ex plus .3ex}{0.4ex}
\titleformat*{\section}{\large\bfseries}
\titleformat*{\subsection}{\normalsize\bfseries}
\newcommand{\papertitle}{Beyond Availability: Delivery and Near-Real-Time\\ Highlights in Multi-Camera Youth Sports Streaming}
\newcommand{\paperabstract}{%
Live-stream availability, media-time advancement and highlight publication are distinct operational outcomes. We measured all three over one weekend session of a youth basketball league, 28 scheduled games on three courts, filmed by unattended phones and streamed through a commercial live-video platform, from deployment records and published artifacts, with film timing from approximate author records. On day~1, across 528 observed stream-minutes in a 69-minute period, playlists listed new video in 99.3\% of conditional ten-second windows while pooled advancement was 0.49 seconds of media per wall-clock second (Delivered Media Ratio, DMR); the six identifiers present throughout accumulated media-time deficits of 20--41 minutes by its end, unrecovered within the trace; three continuing identifiers rose from a pooled DMR of 0.61 to 1.05 during the shutdown wind-down; and court-level arrival unions spent 1.3--2.1\% of interarrival time in long gaps, below every individual stream's occupancy but above the mean of a block-rotation reference. On day~2, under a revised rig, camera streams advanced at a pooled logger-reported DMR of 0.99 over 29.7 arrival-span hours. Above that delivery layer, a proprietary production system, treated throughout as a black box, published branded near-real-time highlights: 11 of 13 scheduled games had a highlight set with system-recorded public availability before the scheduled 15:00 session cutoff, meeting the session-level near-real-time criterion this paper defines, and first recorded sets were within 60, 90 and 120 minutes of scheduled start for 2, 7 and 9 of the 13 games. All 12 nonempty page sets preceded the cutoff at a median scheduled-start lag of 77 minutes; their records contain 293 clip instances, each in landscape and portrait. The public record extended further: a board carried 16 weekend finals from courtside scoresheets, and a recap film closed on all 16. We propose reporting playlist advancement and gap continuity alongside availability, and evaluating near-real-time highlights through explicit output records, named denominators and public schedule anchors, which lets a closed production system demonstrate the capability without disclosing how it works.}
\newif\ifshowframes
\showframestrue

\newcommand{\dmr}{\mathrm{DMR}}

\title{\vspace{-1.2em}\bfseries\papertitle}
\author{Sai Varun Kodathala \qquad Prashanth Pollishetty \qquad Jaylen Cargill \qquad Derek Burgess\\[2pt]
{\small Research and Development, Sports Vision, Inc., Excelsior, MN}\\[1pt]
{\small Contact: \texttt{support@sportsvision.ai}}}
\date{}

\begin{document}
\maketitle

\begin{abstract}
\noindent\paperabstract
\end{abstract}

\section{Introduction}
\label{sec:intro}

A live stream is usually judged first by whether it is up. Dashboards report connected inputs and uptime, and a liveness probe asks whether the playlist is still advancing. Player-side studies go further and measure join time, buffering and live latency as a viewer experiences them \cite{wang2016periscope,siekkinen2016periscope,dobrian2011quality,krishnan2012quality}. A playlist liveness indicator says whether new media keeps being listed. It does not say how much media time the flow carries, and media time delivered still says nothing about what reaches an audience as a product.

Youth and amateur sport is a setting where both differences matter. Games are filmed by phones, several courts run at once in one building, the uplink is whatever the venue provides, and no engineer is on site. Participation is large: more than eight million participants in United States school sport in 2024--25, as reported in \cite{kodathala2026prompt}. The streams feed viewers, recordings and automated production.

This paper reports a field study of one such deployment across both layers: one weekend session of a youth basketball league, 28 scheduled games on three adjacent courts, filmed by unattended phones and streamed through a commercial live-video platform. On day~1 we observed the delivery layer: the live playlists that a viewer's player reads. The central condition is stated up front: \emph{across 528 observed stream-minutes in a 69-minute period, pooled playlist advancement was 0.49 seconds of media per wall-clock second}, about 29 seconds of newly listed media time per wall-clock minute, while the playlists kept listing new media. Degradation appeared as \emph{persistent partial playlist advancement}: inside their listing spans, streams listed new video in 99.3\% of ten-second windows, a level at which binary liveness alone conceals the magnitude of under-advancement, while the accumulated media-time deficits remained outstanding at the end of the observed trace.

On day~2, run with a revised rig whose camera streams advanced at a median ratio of 1.00 within observed spans, we measured the layer above: what got \emph{published} during the deployment, and how quickly. An automated production system ran during the live session, and branded highlight sets' public availability on per-game pages was system-recorded within the scheduled session; finals from the league's courtside scorekeeper sheets went onto a public board; and recap films followed. The production method, from clip selection to the establishing of finals from sheets, is proprietary and treated as a black box. What we measure is the output: counts, games, times, forms and the published record's coverage, each number tracing to a recorded log or a published page. We call a highlight set \textbf{session-level near-real-time (NRT)}, a convention of this paper, when its recorded public-availability time precedes the \emph{session cutoff}, the scheduled end of the day's final game slot (Section~\ref{sec:metrics}).

The paper evaluates two implications that operational dashboards invite. First, does frequent playlist advancement establish that media time keeps pace with wall time? Second, does positive sampled status of a game's page-associated angles guarantee a recorded highlight set on that page? The deployment supplies a counterexample to each: day~1's playlists listed almost continuously while advancing at half of real time, and day~2's one zero-clip page sat behind page-associated angles recorded live at all 46 of its slot's snapshots. The two observations come from different days and are reported as separate layer measurements: the first is tested quantitatively across thousands of windows, the second through an output census and one informative missing-output case, so the argument is that different operational questions require separate measurements, not that one layer's performance determines the other's.

We make three contributions:
\begin{itemize}\setlength{\itemsep}{1pt}\setlength{\parskip}{0pt}
\item \textbf{A field characterization of persistent partial playlist advancement} (Sections~\ref{sec:d1}--\ref{sec:d3}): a playlist-side study of day~1 at DMR 0.49 over 528 stream-minutes, with its deficit, gap and continuity structure; a matched-identifier comparison across the shutdown wind-down, in which the three streams that kept running rose from 0.58--0.63 to 1.00--1.09 within minutes as the number of listing identifiers fell; and cross-camera gap complementarity read against a rotation null.
\item \textbf{An output-side accounting of near-real-time highlights under separately measured delivery} (Sections~\ref{sec:t2}--\ref{sec:rates}): the full per-page ledger of day~2's 293 published clips (11 of 13 scheduled games with a set before the session cutoff; first sets within 60/90/120 minutes for 2/7/9 of 13; all 12 timed sets pre-cutoff at a median of 77 minutes), the published 16-final board and the films, and the rate analysis, with day-2 camera streams at a median DMR of 1.00 measured alongside.
\item \textbf{Metrics and reporting conventions for both layers} (Sections~\ref{sec:metrics} and~\ref{sec:discussion}): Delivered Media Ratio, gap occupancy and windowed continuity, computable from playlist logs alone, and a method-blind output-side reporting set (the ledger, rates with named denominators, latency against a public anchor, a named session cutoff) under which a closed production system can be held to near-real-time highlight claims.
\end{itemize}

\section{Related Work}
\label{sec:related}

\textbf{Measuring live video delivery.} Measurement studies of user-generated live streaming describe the delivery chain and its delays \cite{wang2016periscope}, the quality of experience of mobile live broadcasts \cite{siekkinen2016periscope} and the workload of crowdsourced live platforms \cite{zhang2015twitch}. Player-side studies show that buffering is the strongest factor in engagement, most of all for live content \cite{dobrian2011quality}, and that stream quality causally affects viewer behavior \cite{krishnan2012quality}; buffer occupancy is the signal on which rate adaptation acts \cite{huang2014buffer}. Livelyzer \cite{zhu2021livelyzer} isolates the first-mile ingest leg and measures how broadcaster applications react to emulated uplink conditions, one broadcaster at a time. Those studies instrument clients, broadcasters or platform infrastructure directly; we instrument none of these, and rendered playback in particular is not measured here. Our vantage point requires no client, broadcaster or platform instrumentation: passive observation of the segmented playlists \cite{rfc8216} of several broadcasters that share one venue network during an operating period of a shared-venue event, which shows how far media time advances and how the cameras relate, but not what a player rendered.

\textbf{Video analytics under constrained delivery.} Analytics systems treat bandwidth as something to adapt to: AWStream \cite{zhang2018awstream} and DDS \cite{du2020dds} trade stream quality against inference accuracy, Chameleon \cite{jiang2018chameleon} tunes analysis configurations over time, Reducto \cite{li2020reducto} filters frames at the camera, and streaming perception \cite{li2020streaming} scores a model against the state of the world when its output is ready. There, degradation is a control variable chosen by the system, and the pipelines' internals are open to the experimenter. In our deployment degradation was observed rather than experimentally imposed, and the production system above the streams is measured from its outputs alone.

\textbf{Sports video, highlights and multi-phone capture.} Benchmarks for action spotting and fine-grained recognition in sport \cite{giancola2018soccernet,deliege2021soccernetv2,shao2020finegym} are built from complete broadcast or curated recordings. Automated highlight production systems have been described and evaluated by their builders, including live deployments at professional tournaments \cite{merler2019excitement}; there, selection quality and architecture are reported by authors with full access to the system. We measure something different and from the opposite side: the \emph{publication behavior} of a closed production system at a live amateur event, from its outputs alone, with the method off limits, which is closer in spirit to a reporting standard than to a benchmark. MoVi \cite{bao2010movi} showed that several phones at one social event carry complementary views, and our earlier study of amateur volleyball \cite{kodathala2026prompt} evaluated analysis on recordings after the event. These studies do not jointly characterize playlist advancement, cross-camera arrival complementarity and near-real-time highlights at a shared-venue amateur sports event, which is what this paper adds.

\section{Deployment and Study Design}
\label{sec:design}

\textbf{Event.} One weekend session of a youth basketball league in a three-court community gym in the United States: 28 scheduled games in hourly slots from 10\,AM, 15 on day~1 and 13 on day~2, three courts in parallel until each day's final slot, courts separated by divider curtains. Games started and ended on the officials' schedule, not on the clock. Day~1 is the day whose delivery layer we trace in depth; day~2 is the day whose publication output we account for in full; the published league record and the films are reported for the whole weekend. The per-game highlight product ran for the first time on day~2, day~1's published outputs being its finals and an evening film, which fixes the asymmetric design: there is no day-1 publication ledger to match.

\begin{figure}[t]
\centering
\includegraphics[width=0.66\columnwidth]{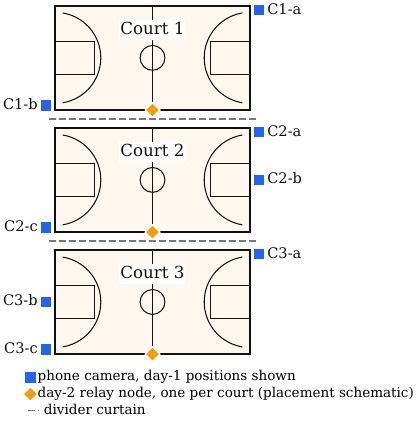}
\caption{Venue and day-1 camera positions (schematic, not to scale): eight phone cameras cover three adjacent courts. Day~2 filmed each court from three positions and added a relay node per court; the relay marker's placement is schematic, and day-2 camera positions are not drawn.}
\label{fig:venue}
\end{figure}

\textbf{Capture.} On day~1, eight phones were deployed for court-long streaming, two on Court~1 and three each on Courts~2 and~3 (Figure~\ref{fig:venue}), all on the venue's wireless network. On day~2, phones covered each court from three positions on court-long streams, each court's per-game streams were republished by a relay node at the court, and the phones' court-long streams ran in parallel, so the rig differed between the days. No operator attended the cameras during play; on day~2 a coordinator monitored capture health remotely.

\ifshowframes
\begin{figure}[t]
\centering
\includegraphics[width=0.49\columnwidth]{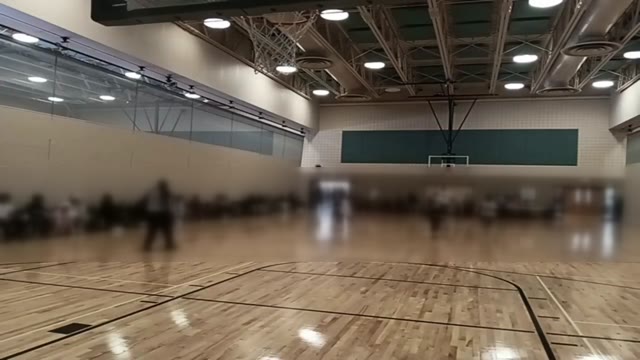}\hfill
\includegraphics[width=0.49\columnwidth]{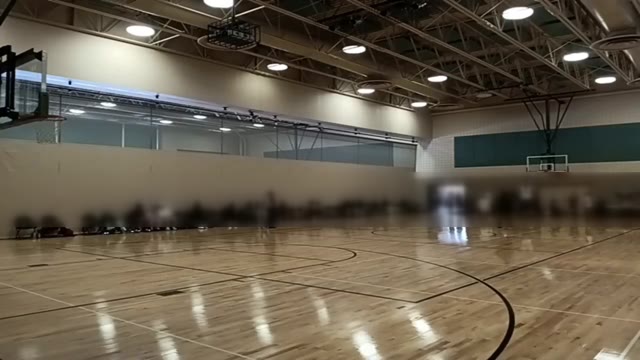}
\caption{Frames from the stored streams of two camera positions on Court~2 during one day-1 game (left: C2-b, right: C2-c; different moments). The band containing players, officials and spectators is blurred for publication.}
\label{fig:frames}
\end{figure}
\fi

\textbf{Delivery path.} Each phone pushed video to a commercial live-video platform, which transcoded it and served it on a public watch page as HTTP Live Streaming \cite{rfc8216}\ifshowframes{} (Figure~\ref{fig:frames})\fi. Each game was also published as its own set of streams derived from the camera streams: on day~1, 35 per-game streams across the 15 games, derived by the platform and stored; on day~2, per-game streams republished through the court relay nodes (35 relay streams) plus 7 published directly from phones.

\textbf{Day-1 playlist trace.} From 13:38 to 14:55 local time a recorder in a cloud region polled the top-rendition media playlist of every live camera stream, one independent loop per stream; the poll counts and timing statistics of this paragraph cover the camera streams, and the per-game streams enter only the stored-stream comparison of Section~\ref{sec:d1}. A poll started 1.0\,s after the previous one started, or when the previous one and its segment checks had finished, whichever was later. An \emph{arrival} is a poll that lists at least one segment not seen before (the first poll of a stream is excluded); it is timestamped at request start and carries the summed \texttt{EXTINF} durations of its new segments. The \emph{main observation period} $P$ is the half-open interval [13:38:00, 14:47:00), 69 minutes, which ends where the shutdown-related decline in listing identifiers began as the phones were switched off by hand. In $P$ the recorder made 31,303 polls, none of which failed. The interval between polls had a median of 1.0\,s, a 99th percentile of 1.5\,s and a maximum of 3.3\,s; responses took a median of 0.42\,s (99th percentile 0.59\,s, maximum 1.6\,s). These figures give the typical arrival-time resolution, approximately one second, and we report gaps in whole seconds. The trace holds 11,307 segments (median duration 1.03\,s) with no discontinuity tag, and no missing media sequence numbers were observed within the observed sequence ranges.

\textbf{What the day-1 trace establishes.} The trace records \emph{media time listed at the observed playlist endpoint}. Two side checks tie listing to retrievable video: the recorder sent a one-byte range request for every newly listed segment and all were answered with a size, and about every two minutes it demultiplexed a twelve-second sample of each stream (264 samples), all of which returned frames, at a median of 28.7 frames per second and with 6.0\% of sampled media time in frame-timestamp holes longer than 80\,ms. Segments were not downloaded in full and no player was run, so the trace does not establish what a viewer saw, when a player would have stalled, or which seconds of play the listed media shows; playlists carry no capture timestamps. For the delivery layer, \emph{delivered} always means listed in the live playlist.

\textbf{Day-1 populations.} Nine stream identifiers appeared for the eight cameras. Six listed throughout $P$. On Court~3 one identifier stopped at 14:22, a second stopped at 14:37 and a new one began at 14:38; the logs do not show which phone restarted, so identifiers are not merged and individual phones on Court~3 are not identified. The \emph{span} of an identifier is the run of whole minute bins from its first to its last arrival in $P$. The \emph{conditional} population is the 528 stream-minutes inside spans; the \emph{scheduled} population is eight cameras for 69 minutes, 552 camera-minutes, in which the 24 minutes outside every span count as empty (Table~\ref{tab:views}). Ten-second windows are the six clock-aligned windows of each minute bin.

\textbf{Ramp-down.} From 14:47 on day~1 the phones were switched off by hand in groups while the recorder ran; the order was not planned and the instants were not timed. The number of streams in a minute is the number of identifiers with at least one arrival in it.

\textbf{Stored streams.} For each of day~1's 35 per-game streams over the whole day we take the platform's start and end times and the duration of video stored, and define the \emph{archive ratio} as stored duration over the time between start and end. It is a different observable from DMR and is reported separately.

\textbf{Network tests.} On day~1 between 14:02 and 14:28, inside $P$, a browser test was run six times on phones at the court doors on the venue network. It measured latency before an upload and then a sustained upload of 20--30\,s, counting the seconds in which no bytes went through. These tests are context only, and they add load of their own.

\textbf{Day-2 playlist trace.} A logging service polled the media playlist of every live stream and recorded, per poll, the HTTP status, latency, and newly listed segments with durations; it also probed segment sizes and periodically demultiplexed short samples (``frame probes''). The day holds 350,493 polls across the polled endpoints; 1.0\% returned a non-200 status and are excluded. 53 stream identifiers show two or more arrivals, and their arrival spans sum to 63.4 span-hours (the class rows of Table~\ref{tab:classes} round to 63.3); the poll count exceeds what those spans at the roughly two-second cadence would give because an endpoint is polled for as long as it is registered, including while it lists nothing new. Polling cadence is about two seconds and less uniform than day~1's dedicated recorder, so day-2 gap statistics are subject to polling-resolution and cadence effects, for which we derive no one-sided bound; all day-2 comparisons use this one instrument and share its cadence and failure handling. Class-level $G_6$ pools the gaps of a class's streams, weighting each gap by its length. Spans run from first to last arrival, identifier restarts leave the time between an identifier's spans outside every span, and one scheduled game was not played; whole-span DMRs are the logger's reported totals over each identifier's span, so we refer to them as logger-reported whole-span values. Day-2 camera spans are conditional on listing, the analogue of day~1's conditional population. For scale, three camera positions across the 13 scheduled hourly game-slots correspond to 39 nominal camera-position-hours (36 over the 12 represented games), and the accumulated camera identifier-span duration is 76\% of that nominal quantity; this is a nominal exposure comparison, not measured schedule coverage, since the records do not map span hours onto scheduled exposure, and it is not strictly analogous to day~1's scheduled DMR of 0.46 (Table~\ref{tab:views}), whose exposure mapping is exact. At the roughly two-second cadence the 350,493 polls correspond to about 195 endpoint-hours of polling against the 63.4 arrival-span hours, consistent with polling registered endpoints outside their arrival spans; neither that allocation nor per-class poll quality is recorded.

\textbf{Operation log.} On day~2 a coordinator process snapshotted the deployment about once a minute: which streams were live, each camera's state, and the public watch link of each game page. It holds 229 usable snapshots over the 263 minute-bins from 10:04 to 14:26 inclusive; rows recording polling errors rather than state, and minutes with no row, account for the remainder, so the log establishes sampled states, not continuous availability. The snapshots carry 1,423 camera-state checks (94.5\% ``ok''; an average of 6.2 per snapshot, as not every snapshot checks every camera) and a median of 16 angles live at once, where an ``angle'' is any live stream of a court, camera streams and their per-game republications counted together, so the count exceeds the nine camera positions.

\textbf{Publication record.} For each day-2 game page, the publication record provides the number, durations and orientations of the published clips and the recorded time of public availability, to the second, on the deployment's own clock, the same clock the schedule and the operation log use. That timestamp means \emph{system-recorded public availability}: the system's record of when the set was being publicly served, not independently verified audience availability. The timestamp stamps the set as a whole, one per page: the record attaches the clip counts, durations and both orientations to that set, does not time individual clips or orientations separately, and does not track whether a page was later updated, so per-page counts describe the set as recorded; an external replication would poll the public pages directly (Section~\ref{sec:discussion}). Recap film timing comes from the authors' approximate records and sits outside the measured claims.

\textbf{Scorekeeper sheets and the board.} The league keeps score on paper sheets at each court; the sheets are the official record. Over the weekend 25 sheet photographs were captured courtside; photographs and games need not correspond one to one. The public board reports published finals as two team names and two final scores; the method by which a final is established from a sheet lies inside the same disclosure boundary as the rest of the production system. The board's contents (teams, scores, court, slot) and, for day~2, the recorded publication times of five of its six finals are the observables this paper uses. We analyze no sheet contents beyond the published finals.

\textbf{Measurement scope.} The production system is proprietary and treated as a black box; that it ran automated is an author-reported deployment characteristic, not a measured result. For the highlights layer the paper measures outputs: counts, timing, coverage, duration, orientation, and the published record, the view available from the public pages and from the delivery and publication logs.

\section{Metrics}
\label{sec:metrics}

Let stream $s$ have arrivals at times $t_{sj}$ carrying $d_{sj}$ seconds of media. For a half-open wall-clock window $w$, $M_s(w)=\sum_{j:\,t_{sj}\in w} d_{sj}$ is the media time first listed in $w$; an arrival's media is assigned whole to the window of its poll.

\textbf{Delivered Media Ratio.}
\begin{equation}
\dmr_s(w) = M_s(w)\,/\,|w| .
\end{equation}
Pooled values are ratios of totals, $\sum_s M_s(w_s)/\sum_s |w_s|$. $\dmr=1$ means that listed media time equals elapsed time over the window. It is an accounting ratio and an operational statistic: it is not a count of lost frames, it does not locate a cause along the path, and it does not say which seconds of the event are absent or whether they exist upstream. We use one-minute bins for time series. On day~2's instrument, an arrival is a 200 poll listing at least one segment whose media sequence number was not seen before on that identifier, so a segment re-listed later counts once; because that logger also sees backlog that a stream lists late, a whole-span DMR can exceed 1. On day~2 no camera stream exceeded 1.05, which bounds the net whole-span surplus of any identifier at about 5\% of its exposure; it does not bound gross backlog within spans, where delayed listing and under-delivery can offset, and says nothing about exposure outside spans.

\textbf{Arrival gaps and gap occupancy.} A gap $g_i$ is the time between consecutive arrivals of a stream inside the period. With one-second polling, gaps cluster at whole seconds, so thresholds sit half-way between steps: a gap of $k$\,s or more is one with $g_i \ge k-0.5$. Gap occupancy
\begin{equation}
G_k = \sum\nolimits_i g_i\,\mathbf{1}[g_i \ge k-0.5] \,\big/\, \sum\nolimits_i g_i
\end{equation}
is the share of time spent in such gaps, counting each qualifying gap whole. The denominator sums the gaps themselves, the time from a stream's first to its last arrival inside the period, so exposure before the first and after the last arrival is excluded; the span-based shares in the tables read against this interarrival exposure. Segmented delivery has gaps by construction, so they are read against a reference: the same streams at reduced concurrency. $G_k$ describes playlist advancement; it is not a measure of viewer stall time.

\textbf{Cumulative deficit.} $B_s(t)=(t-t_{s,0})-M_s([t_{s,0},t))$, with $t_{s,0}$ the start of the span. Minutes with $\dmr>1$ reduce it, so a deficit that keeps growing separates sustained under-delivery from batching that is made up within the trace.

\textbf{Windowed continuity.} For a set $\mathcal{W}_s$ of non-overlapping windows of length $W$ and a threshold $\tau$,
\begin{equation}
\mathrm{C}_{W,\tau}(s) = \left|\{w\in\mathcal{W}_s : M_s(w) \ge \tau\}\right| \,/\, \left|\mathcal{W}_s\right| .
\end{equation}
$\mathrm{C}_{10,0^{+}}$, the share of ten-second windows with $M_s(w)>0$, is a binary liveness measure; raising $\tau$ toward $W$ turns it into a delivery measure.

\textbf{Court-level quantities.} A court's arrival process is the union of the arrivals of its stream identifiers, which does not depend on which phone an identifier belongs to; court-level gaps and $G_k$ are computed on it. For media volume we report the capped share $S=\frac{1}{|\mathcal{W}|}\sum_{w}\min\!\big(1,\max_s M_s(w)/|w|\big)$ over the 414 ten-second windows of $P$, choosing the best identifier per window, against the same quantity for the best single identifier. The union measures continuity of playlist arrivals, the capped share measures listed media volume within aligned windows, and neither establishes common capture-time coverage: which seconds of play the cameras jointly show is not observable here.

\textbf{Rotation null.} To ask whether the long gaps of a court's cameras coincide, we compare the observed court-level $G_6$ with a null in which the arrival trace of every identifier but one is rotated by an independent random offset. In the \emph{block} form each trace is rotated inside each ten-minute block of $P$ separately (offset uniform between 30\,s and the block length less 30\,s, wrapping within the block), which keeps each identifier's presence and its slow variation in place; in the \emph{full} form it is rotated around the whole period (offset between 120\,s and $|P|-120$\,s). Offsets are continuous, statistics are computed on the rotated arrival times, and each null has 2,000 draws. Block rotation preserves block-level activity rather than exact within-block presence, and rotation still removes shared variation faster than the block, so the null is a descriptive reference for alignment, not an identification of mechanism or a model of independent cameras.

\textbf{Publication latency.} Game clocks are not recorded, so latency is anchored on the game's \emph{scheduled slot start}, which is public and exact. Writing $S$ for the scheduled start, $E$ for the unobserved actual game end and $P$ for recorded publication, we measure $P-S$; the game-end-relative lag $P-E=(P-S)-(E-S)$ would need game clocks, which were unavailable in this deployment. Latency is reported per publication set (one per page); the distinct-game view, counting each game once at its first recorded availability, is given alongside it.

\textbf{NRT highlights.} A highlight set is session-level near-real-time when its system-recorded public-availability time precedes the session cutoff, defined as the scheduled end of the day's final game slot: 15:00 on day~2, since the last slot opens at 2\,PM and slots are one hour. The cutoff is a recorded, reproducible boundary taken from the public schedule; the day's last recorded playlist arrivals occurred shortly after 15:00, useful context rather than part of the definition, and the last recorded highlight set preceded them. The criterion's inputs are recorded quantities only; it allows the greatest scheduled-start-relative lag for opening-slot games, with slack running up to just under 300 minutes for the opening slot and just under 60 for the final one, and the fixed-threshold lag profile of Table~\ref{tab:rates} reads alongside it. The day-2 finals, three of which were recorded after the cutoff, show that the cutoff separates publication outcomes in this deployment; for highlight sets, the session criterion classifies 11 of 13 scheduled games as receiving NRT highlights, and the scheduled-start lag distribution of Section~\ref{sec:clips} distinguishes their publication times within that boundary.

\textbf{Output rates.} \emph{Coverage} is games with a given output over a stated denominator; we report both scheduled games (28 for the weekend, 13 for day~2) and \emph{operationally represented} games (27: 15 on day~1, entering by at least one per-game stream, plus the 12 day-2 games entering by public pages); the scheduled denominator is primary, and the two day-specific inclusion rules are as stated here. \emph{Finals yield} is published finals over captured sheet photographs. \emph{Clip rate} is clips over represented game-hours, where a represented game-hour is the nominal one-hour slot of a game with a page; it measures output density over the covered schedule, not sustained processing throughput, and with hourly slots it coincides with clips per represented game. Each rate names its numerator and denominator in Table~\ref{tab:rates}, and Table~\ref{tab:semantics} collects the observation units, exposures and anchors of the paper's main quantities.

\begin{table}[t]
\centering
\caption{Observation units, exposures and anchors of the main quantities.}
\label{tab:semantics}
\footnotesize
\setlength{\tabcolsep}{2.0pt}
\begin{tabular}{llll}
\toprule
quantity & unit & exposure / anchor & meaning \\
\midrule
day-1 DMR & identifier & minute bins in span & listed media / wall time \\
day-2 DMR & identifier & logger arrival span & logger-reported ratio \\
gap occ.\ $G_k$ & gap & first--last arrival & exposure share in gaps \\
highlight lag & page set & sched.\ slot start & recorded avail.\ $-$ start \\
NRT coverage & sched.\ game & 15:00 cutoff & first set precedes cutoff \\
clip density & pub.\ instance & repr.\ game-hour & recorded output density \\
finals cover.\ & pub.\ matchup & sched./repr.\ games & board entry present \\
\bottomrule
\end{tabular}
\end{table}

\section{Results}
\label{sec:results}

\subsection{Day 1: listing almost continuously, yet under half of real time}
\label{sec:d1}

\begin{table}[t]
\centering\small
\caption{Day~1's main observation period under binary liveness and under delivery measures, for both populations. Six of the 22 empty conditional windows lie in the first or last minute of an identifier that began or ended inside the period.}
\label{tab:views}
\setlength{\tabcolsep}{4pt}
\begin{tabular}{lrr}
\toprule
 & conditional & scheduled \\
\midrule
Camera- or stream-minutes & 528 & 552 \\
Wall-clock time (s) & 31,680 & 33,120 \\
Ten-second windows & 3,168 & 3,312 \\
\quad of which empty & 22 & 166 \\
\midrule
Windows with new video, $\mathrm{C}_{10,0^{+}}$ & 99.3\% & 95.0\% \\
Minutes with new video & 100\% & 95.7\% \\
Court-minutes with new video & \multicolumn{2}{c}{100\% (207 of 207)} \\
\midrule
Windows with $\ge 2$\,s of video & 92.2\% & 88.2\% \\
Windows with $\ge 5$\,s of video & 43.5\% & 41.6\% \\
Windows with $\ge 9$\,s of video & 7.0\% & 6.7\% \\
Media listed (s) & \multicolumn{2}{c}{15,381} \\
DMR & 0.49 & 0.46 \\
\bottomrule
\end{tabular}
\end{table}

\begin{table}[t]
\centering\small
\caption{Per-identifier ledger for day~1's main observation period. Span in whole minutes; deficit is span minus listed media; $G_6$ is the share of time in arrival gaps of 6\,s or more. C3-n is the identifier that began at 14:38. Media is rounded per row; totals use unrounded values.}
\label{tab:ledger}
\setlength{\tabcolsep}{3.2pt}
\begin{tabular}{lrrrrrrr}
\toprule
 & span & media & & deficit & empty & gap p50/ & \\
Stream & (min) & (s) & DMR & (min) & win. & p90 (s) & $G_6$ \\
\midrule
C1-a & 69 & 1,734 & 0.42 & 40.1 & 3 & 3 / 6 & 25.4\% \\
C1-b & 69 & 2,942 & 0.71 & 20.0 & 1 & 2 / 4 & 4.3\% \\
C2-a & 69 & 1,668 & 0.40 & 41.2 & 3 & 3 / 6 & 28.2\% \\
C2-b & 69 & 1,764 & 0.43 & 39.6 & 2 & 3 / 6 & 24.0\% \\
C2-c & 69 & 1,664 & 0.40 & 41.3 & 3 & 3 / 6 & 27.5\% \\
C3-a & 69 & 2,619 & 0.63 & 25.3 & 1 & 2 / 4 & 4.4\% \\
C3-b & 45 & 1,079 & 0.40 & 27.0 & 1 & 3 / 6 & 25.3\% \\
C3-c & 60 & 1,617 & 0.45 & 33.1 & 4 & 3 / 5 & 20.2\% \\
C3-n & 9 & 294 & 0.54 & 4.1 & 4 & 2 / 5 & 16.6\% \\
\midrule
Court 1 & 138 & 4,676 & 0.56 & 60.1 & 4 & 3 / 5 & 14.8\% \\
Court 2 & 207 & 5,096 & 0.41 & 122.1 & 8 & 3 / 6 & 26.6\% \\
Court 3 & 183 & 5,609 & 0.51 & 89.5 & 10 & 3 / 5 & 15.3\% \\
All & 528 & 15,381 & 0.49 & 271.7 & 22 & 3 / 5 & 19.6\% \\
\bottomrule
\end{tabular}
\end{table}

\begin{figure}[t]
\centering
\includegraphics[width=\columnwidth]{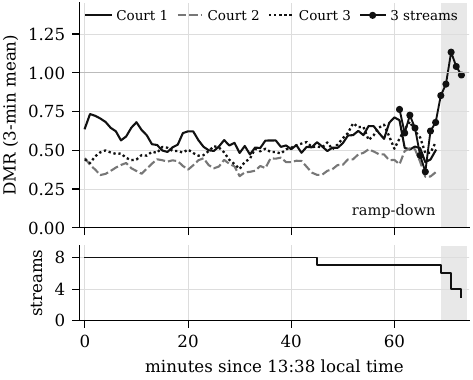}
\caption{Day~1: DMR per court over the trace (top; three-minute mean) and number of stream identifiers listing in each minute (bottom). Markers: the three streams that kept running, per minute. Listing sits near one half for over an hour and reaches 1 within minutes once streams are switched off (shaded).}
\label{fig:time}
\end{figure}

\begin{figure}[t]
\centering
\includegraphics[width=\columnwidth]{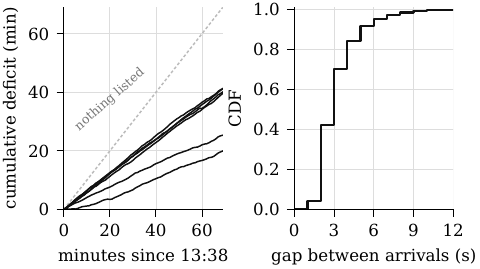}
\caption{Day~1. Left: cumulative deficit $B_s(t)$ of the six identifiers that listed throughout the main period; the dashed diagonal is a playlist that lists nothing. Right: distribution of gaps between consecutive arrivals of the same stream, pooled over the nine identifiers, in whole seconds (9,785 gaps).}
\label{fig:dist}
\end{figure}

\textbf{Liveness view.} Inside spans, playlists listed new video in 99.3\% of ten-second windows (3,146 of 3,168; Table~\ref{tab:views}). Away from the starts and ends of identifiers no stream had two consecutive empty windows, and the figure stays between 99.1\% and 99.4\% for all ten whole-second alignments of the window grid. Over the scheduled population, which adds the 24 camera-minutes on Court~3 with no listing identifier, it is 95.0\% of windows and 95.7\% of camera-minutes. The scheduled view thus exposes 24 missing camera-minutes while scoring the remaining exposure as almost continuously live.

\textbf{Delivery view.} Over the same 528 stream-minutes the playlists listed 15,381\,s of media in 31,680\,s, a DMR of 0.49 (median over stream-minutes 0.45; 10th and 90th percentiles 0.31 and 0.70); over the scheduled population it is 0.46. In 60.2\% of stream-minutes the playlist advanced by less than half a minute, and in 1.9\% by at least 54\,s. The same ten-second windows show the contrast as $\tau$ rises: 99.3\% held some video, 92.2\% at least 2\,s, 43.5\% at least 5\,s and 7.0\% at least 9\,s. The level was stable for over an hour (Figure~\ref{fig:time}) and differed by identifier, from 0.40 to 0.71 (Table~\ref{tab:ledger}).

\textbf{The deficit was not recovered within the trace.} A playlist that lists media late but completely would show DMR below 1 followed by DMR above 1. The six identifiers that listed throughout $P$ instead accumulated deficits of 20 to 41 minutes on near-straight trajectories (Figure~\ref{fig:dist}); four of them had no minute above real time, and the largest single-minute recovery was 12\,s. During the ramp-down the highest minute of any stream was 1.23, and the last streams ended between 14:52 and 14:54 with their deficits outstanding. Whether the unlisted media was never sent, was dropped, or remained queued upstream cannot be seen from the playlist, so this is an unrecovered media-time deficit over the observed interval and not a statement about permanent loss.

\textbf{Arrival structure.} In the three-minute late ramp-down interval (Section~\ref{sec:d2}), three streams listed about 2.0\,s of media every 2\,s: the median gap was 2\,s, the 90th percentile 3\,s, and no gap reached 4\,s. In $P$, arrivals were both slower and smaller: the median gap was 3\,s and the median arrival carried 1.3\,s of media. The tail grew most: the 90th-percentile gap was 5\,s, the 99th 9\,s and the longest 20\,s. Gaps of 6\,s or more, absent in the reference, numbered 837 and took 19.6\% of the time ($G_6$); gaps of 11\,s or more numbered 55 and took 2.3\%. Only two of the 837 contained an interval between polls longer than 2\,s, and timestamping arrivals at response completion gives $G_6=19.5\%$. The choice of threshold matters at this resolution: gaps of a nominal 5\,s straddle a 5.0\,s cut, so we do not use one. Under-advancement was spread across frequent short gaps and smaller arrivals, not concentrated in a few long outages.

\textbf{Stored streams.} Day~1's per-game streams give a figure for all 15 games on the separate archive-ratio observable. They stored 575.1 minutes over 1,678 minutes between stream start and end, a pooled archive ratio of 0.34 (median 0.33, range 0.11--0.96). These streams add a processing hop and include time before and after play. For the 17 per-game streams whose lifetime overlapped the playlist trace, the media they listed over the common interval, observed by the same recorder with polls kept outside the camera-stream counts of Section~\ref{sec:design}, was a median of 0.80 of what their source camera stream listed (interquartile range 0.79--0.84, range 0.26--1.06), so they are not replicas of the camera streams. In the stored video the median frame rate was 29.5 frames per second and timestamp gaps amounted to 2.0\% of its duration (690\,s of 575.1\,min): the stored recordings do not show a reduction in nominal frame rate of anything like the size of the media-time shortfall. The archive ratio derives from the same camera streams through further processing; we read it as context that is suggestive, not demonstrative, that under-delivery extended beyond the traced 69 minutes, and not as an estimate of DMR.

\subsection{Day 1: matched streams reached real time as concurrent listings fell}
\label{sec:d2}

\begin{table}[t]
\centering\small
\caption{Day~1 ramp-down. Streams: identifiers with at least one arrival in the minute. DMR per minute of the three streams that kept running, and the mean over all streams listing.}
\label{tab:ramp}
\setlength{\tabcolsep}{4pt}
\begin{tabular}{lccccc}
\toprule
Local time & streams & C1-b & C3-a & C3-n & all \\
\midrule
14:39--14:46 & 7 & 0.63 & 0.62 & 0.58 & 0.49 \\
14:47 & 6 & 0.92 & 0.83 & 0.81 & 0.64 \\
14:48 & 6 & 0.83 & 1.12 & 0.82 & 0.66 \\
14:49 & 4 & 1.16 & 1.00 & 1.23 & 1.00 \\
14:50 & 4 & 1.09 & 1.02 & 1.02 & 0.84 \\
14:51 & 3 & 1.02 & 0.97 & 0.97 & 0.99 \\
\bottomrule
\end{tabular}
\end{table}

Seven identifiers listed in every minute from 14:39 to 14:46; six in 14:47 and 14:48, four in 14:49 and 14:50, and three in 14:51 (Table~\ref{tab:ramp}). These counts are read from the playlists and are not a direct record of how many phones were sending. The three streams that kept running stopped listing between 14:52 and 14:54.

A within-stream comparison removes the change in composition. Over the eight seven-stream minutes [14:39, 14:47) the three streams listed 0.63, 0.62 and 0.58 of real time (0.61 pooled; 480\,s and 161--177 arrivals each). Over [14:49, 14:52), with four, four and three streams listing, they listed 1.09, 1.00 and 1.07 (1.05 pooled; 180\,s and 84--88 arrivals each), and in the single three-stream minute 1.02, 0.97 and 0.97. The lowest minute of any of the three in the later interval (0.97) exceeds the highest minute any of them had in the earlier one (0.89); the two transition minutes, in which streams were being switched off, are not used. Their arrival process changed with it: the 90th- and 99th-percentile gaps fell from 4 and 10\,s to 3 and 3\,s, the median arrival grew from 1.6 to 2.0\,s of media, and $G_6$ fell from 13.8\% (22 gaps) to zero.

The network tests are consistent with a constrained uplink: the six sustained uploads averaged between 0.7 and 4.7\,Mbit/s, 49\% of their seconds passed no bytes, and median latency before upload was 206\,ms; they do not measure the venue's aggregate capacity. The wind-down was single and unplanned, with the venue network uninstrumented and games ending as streams were switched off, so this is a matched-identifier observational comparison, not a controlled load experiment: the within-identifier change is consistent with relief of a constraint the streams shared, whose location is unresolved, and the late ramp-down interval [14:49, 14:52), in which the listing population was still falling, serves as the reduced-concurrency observational reference.

\subsection{Day 1: court unions cut long-gap exposure, residual alignment above rotation}
\label{sec:d3}

\begin{table}[t]
\centering\small
\caption{Arrivals per court in day~1's main observation period: one stream against the union of the court's streams. Rotation null in block form, 2,000 draws; the full form is given in the text. $S$: capped media share over 414 ten-second windows.}
\label{tab:comp}
\setlength{\tabcolsep}{2.4pt}
\begin{tabular}{lccc}
\toprule
 & Court 1 & Court 2 & Court 3 \\
\midrule
Cameras / stream identifiers & 2 / 2 & 3 / 3 & 3 / 4 \\
Gap p50 / p90, one stream (s) & 3 / 5 & 3 / 6 & 3 / 5 \\
Gap p50 / p90, union (s) & 1 / 3 & 1 / 2 & 1 / 2 \\
Longest gap, union (s) & 12 & 11 & 12 \\
Windows with no arrival, union & 0 & 0 & 0 \\
\midrule
$G_6$, one stream (pooled) & 14.8\% & 26.6\% & 15.3\% \\
$G_6$, best single identifier & 4.3\% & 24.0\% & 4.4\% \\
$G_6$, union (number of gaps) & 2.1\% (12) & 1.3\% (7) & 1.6\% (8) \\
\quad block null, mean & 0.5\% & 0.3\% & 0.2\% \\
\quad block null, 95\% range & 0--1.1 & 0--0.8 & 0--1.0 \\
All listing streams in a gap $\ge 6$\,s & 2.5\% & 4.2\% & 2.5\% \\
\midrule
$S$, best single identifier & 0.69 & 0.42 & 0.62 \\
$S$, best identifier per window & 0.72 & 0.58 & 0.70 \\
\bottomrule
\end{tabular}
\end{table}

Each court had two or three cameras on the same network. On the union of a court's arrivals, $G_6$ fell from 15--27\% for one stream to 1.3--2.1\% (Table~\ref{tab:comp}), and the 90th-percentile gap from 5--6\,s to 2--3\,s. Against the best single identifier of each court the gain is smaller on the two courts that had one strong stream: 4.3\% to 2.1\% on Court~1, 24.0\% to 1.3\% on Court~2 and 4.4\% to 1.6\% on Court~3. One-stream values are taken inside spans and union values over the whole period, so the union also absorbs the minutes on Court~3 with one identifier fewer. Pooled over courts, $G_4$, $G_6$, $G_9$ and $G_{11}$ were 48.2\%, 19.6\%, 5.3\% and 2.3\% for one stream and 6.2\%, 1.7\%, 0.6\% and 0.4\% for the union. The three unions together had 27 gaps of 6\,s or more. No ten-second window on any court was without an arrival, and every one of the 207 court-minutes contained new video. Intersecting the gap intervals directly on a one-second grid, every listing stream of a court was simultaneously inside one of its own gaps of 6\,s or more for 2.5\%, 4.2\% and 2.5\% of the period; these one-second-grid occupancies use the whole period as denominator, not the interarrival exposure of $G_6$, so they do not reconcile with Table~\ref{tab:comp} by inclusion-exclusion, and union long-gap occupancy and simultaneous membership in individual long gaps are distinct quantities.

Merging arrival processes shortens gaps whether or not the streams are related, so the question is how the observed coincidence compares with chance. Media volumes in ten-second windows showed little linear association between identifiers, on the same court (mean Pearson $r=-0.01$ over 7 pairs, range $-0.07$ to $0.06$) as across courts ($-0.04$ over 21 pairs); a pair is eligible with at least ten minutes of common span, which excludes the nine-minute identifier C3-n. Long-gap occupancy in the union nevertheless exceeded the rotation reference. Against the block null the observed union $G_6$ exceeded the null mean on every court (Table~\ref{tab:comp}) and was reached by at most 1 of 2,000 draws; with five- or twenty-minute blocks, or with whole-second offsets that keep the polling lattice, by at most 2. These are empirical exceedance counts under the specified temporal randomization, not significance tests of camera independence. Against the full-period null the result is the same on Courts~1 and~2 (0 and 1 of 2,000 draws); on Court~3, where identifiers come and go and full rotation moves their absences, the null is wider (mean 0.4\%, 95\% range 0--1.7\%) and 71 of 2,000 draws reached the observed value. Our reading is descriptive: the streams of a court sometimes have long gaps together, more than rotated copies of themselves would, and most of the time they do not.

The last rows of Table~\ref{tab:comp} give the volume side. Taking in each ten-second window whichever identifier of the court listed the most media yields a capped share $S$ of 0.58 to 0.72, against 0.42 to 0.69 for the best single identifier; at one-minute grain and without capping, the best identifier per court-minute averaged a DMR of 0.62. This is an oracle choice made with hindsight; switching delay and alignment between cameras were not measured. Whether the cameras list the same or different seconds of play, and hence how much of a game they jointly hold, cannot be decided without capture timestamps.

\subsection{Day 2: delivery under the revised rig}
\label{sec:t2}

\begin{table}[t]
\centering\small
\caption{Day-2 delivery by stream class, from the day's 350,493 playlist polls (1.0\% non-200 responses excluded). DMR$_{\mathrm{pl}}$ is the pooled ratio of class totals; DMR$_{\mathrm{md}}$ the per-identifier median; p50/p99 are arrival-gap percentiles; $G_6$ the share of pooled interarrival exposure in gaps of at least 6\,s, at about two-second polling resolution.}
\label{tab:classes}
\footnotesize
\setlength{\tabcolsep}{2.2pt}
\begin{tabular}{lrrrrrr}
\toprule
 & $n$ & hrs & DMR$_{\mathrm{pl}}$ & DMR$_{\mathrm{md}}$ & p50/p99 (s) & $G_6$ \\
\midrule
cameras (court-long) & 11 & 29.7 & 0.99 & 1.00 & 2.0/3.9 & 0.8\% \\
per-game (relay) & 35 & 30.6 & 0.88 & 1.00 & 2.0/7.0 & 12.9\% \\
per-game (phone) & 7 & 3.0 & 0.96 & 0.94 & 2.0/3.9 & 4.4\% \\
\bottomrule
\end{tabular}
\end{table}

Table~\ref{tab:classes} gives day~2's delivery in the terms of Section~\ref{sec:metrics}. Camera streams advanced at a per-identifier median whole-span DMR of 1.00 and a pooled DMR of 0.99, with the 10th-percentile identifier at 0.99, a 99th-percentile arrival gap of 3.9\,s, 0.8\% of pooled interarrival exposure in long gaps, and frame probes (1,925 over the day) decoding at a median of 30.0 frames per second; the 11 camera-stream identifiers exceed the nine camera positions because a restarted stream appears under a new identifier, as on day~1. The observed camera spans total 76\% of the 39 nominal scheduled camera-position-hours, a scale comparison rather than measured schedule coverage (Section~\ref{sec:design}). The per-game relay streams carry a heavier long-gap tail (12.9\% pooled; class pooled DMR 0.88): it is concentrated, with 12 of the 35 relay streams above 10\% while the class median is 1.3\%; despite it, all 13 pages' public watch links appear in the operation log. The highlight results that follow are therefore reported \emph{alongside} these delivery conditions, and the table characterizes the deployment's observable stream classes; which streams the production system consumed lies inside the disclosure boundary.

Day~2 does not look like day~1: using the same per-identifier median aggregation, day~1's nine identifiers sit at 0.43 (pooled 0.49) against day~2's camera median of 1.00 (pooled 0.99), so the contrast survives the choice of aggregation. The days differ in instrument, cadence, duration and load, and day~2 ran with per-court relay republication and provisioned connectivity, so the two days read as contrasting operating conditions at the same venue rather than a controlled before/after, and the data do not establish that the rig change caused the difference, which is exactly why output claims should be reported alongside measured transport, as Table~\ref{tab:classes} does here. The records also separate the layers directly: the one page that received no clips had all three of its page-associated angles live at every one of its slot's 46 recorded snapshots (Section~\ref{sec:clips}), so positive status at every recorded snapshot of the page-associated angles did not guarantee a published highlight set; the minute sampling is too coarse to rule out trouble between snapshots. The per-game highlight product ran for the first time on day~2 (Section~\ref{sec:design}), so the highlight results describe one day under the delivery conditions of Table~\ref{tab:classes}. Day~1 establishes that playlist liveness can conceal substantial under-advancement; day~2 measures playlist advancement under the revised deployment and separately accounts for the public highlight sets, their recorded availability and their coverage of the schedule.

\subsection{Day 2: near-real-time highlights, page by page}
\label{sec:clips}

\begin{table}[t]
\centering\small
\caption{The full publication ledger of day~2, one row per public page, ordered by recorded availability. Lag is minutes from scheduled slot start; clips are publication instances on that page, each also rendered in portrait; durations count each clip once. The two 1\,PM Court~2 rows are the duplicated matchup (same game, two pages). The scheduled 1\,PM Court~1 game has no page: it was not played as scheduled.}
\label{tab:pages}
\setlength{\tabcolsep}{4pt}
\begin{tabular}{llrrlr}
\toprule
slot & court & clips & clip s & set live & lag (min) \\
\midrule
10\,AM & C3 & 36 & 209.0 & 12:04:16 & 124.3 \\
10\,AM & C1 & 25 & 145.2 & 12:05:24 & 125.4 \\
11\,AM & C3 & 37 & 214.9 & 12:15:29 & 75.5 \\
11\,AM & C2 & 23 & 133.7 & 12:33:23 & 93.4 \\
11\,AM & C1 & 41 & 238.7 & 12:44:34 & 104.6 \\
12\,PM & C3 & 17 & 98.9 & 13:07:06 & 67.1 \\
12\,PM & C2 & 20 & 116.1 & 13:11:37 & 71.6 \\
12\,PM & C1 & 28 & 162.5 & 13:19:23 & 79.4 \\
1\,PM & C2 (a) & 8 & 46.5 & 13:30:19 & 30.3 \\
1\,PM & C2 (b) & 2 & 11.6 & 14:10:14 & 70.2 \\
1\,PM & C3 & 18 & 104.6 & 14:18:16 & 78.3 \\
2\,PM & C1 & 38 & 221.3 & 14:45:20 & 45.3 \\
10\,AM & C2 & 0 & 0 & (none) & -- \\
\midrule
total & 13 pages & 293 & 1,703 & & \\
\bottomrule
\end{tabular}
\end{table}

\begin{figure}[t]
\centering
\includegraphics[width=\columnwidth]{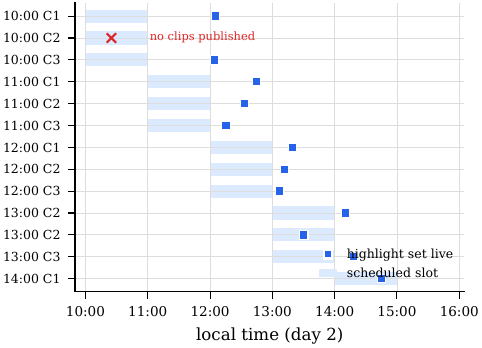}
\caption{Day~2's operation. Each row is a public game page, with its scheduled hour shaded; a square marks the recorded moment the page's highlight set became publicly available. The cross marks the one page that received no clips. One 13:00 matchup has two pages.}
\label{fig:ops}
\end{figure}

Table~\ref{tab:pages} is the day's complete page ledger, and the rest of this section reads it, game-level result first: \textbf{11 of 13 scheduled games received a highlight set before the 15:00 session cutoff}, meeting the NRT highlights criterion of Section~\ref{sec:metrics}. Counting distinct scheduled games at their first recorded set, 2 of 13 were within 60 minutes of slot start, 7 of 13 within 90 and 9 of 13 within 120 (Table~\ref{tab:rates}), and the median first-set lag over the 11 receiving games is 78 minutes.

At the set level, the first set's recorded availability was 12:04:16 and the last 14:45:20 (Figure~\ref{fig:ops}), so all 12 timed sets precede the cutoff, the last by about 15 minutes, at a median lag of 77 minutes from slot start (range 30--125, $n{=}12$); two sets were within 60 minutes, eight within 90 and ten within 120. The distribution has structure: the two opening-slot sets had the longest lags, 124 and 125 minutes, where the criterion allows the opening slot just under 300, and the ten later sets ranged from 30 to 105 minutes, with the last slot's set at 45. The recorded lags varied with slot order; actual game durations were unobserved.

The recorded payload comprises \textbf{293 clips}: 1,703\,s (28.4 minutes) of highlight video, a mean of 5.8\,s per clip, a per-page median of 23 clips (range 0--41), every clip rendered in both landscape and portrait. The 13 pages represent 12 of the 13 scheduled games; the 13th game was not played as scheduled, and 11 of the 12 represented games got at least one clip. Clips are counted as publication instances per page: the duplicated matchup's two pages carry 8 and 2 clips, whether any underlying clip appears on both is not recorded, and we therefore make no distinct-clip claim: the count this paper relies on is 293 publication instances. Durations are counted once per clip, not once per orientation.

Timing claims are set-level under the record semantics of Section~\ref{sec:design} and Table~\ref{tab:semantics}: they assert recorded availability of each page's set, anchored on the scheduled slot start. The page that received no clips stays in the denominator: the operation log records all three of its page-associated angles live at each of its 46 slot snapshots, so the game is represented by a page but has no recorded highlight set.

\subsection{Published results and recap films}
\label{sec:board}

The public record extended beyond the highlight pages: a board carried 16 published finals across the weekend, and two recap films presented game footage and the published scores on later horizons.

\begin{figure}[t]
\centering
\includegraphics[width=\columnwidth]{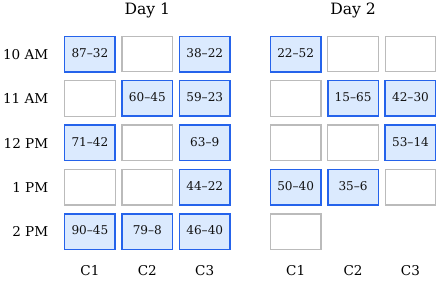}
\caption{Published finals on the public board, by slot and court as the board records them. Shaded cells carry a published final score; empty cells are games streamed (or scheduled) without a published final on the board. Day~2's final slot had one game.}
\label{fig:board}
\end{figure}

\begin{figure}[t]
\centering
\includegraphics[width=\columnwidth]{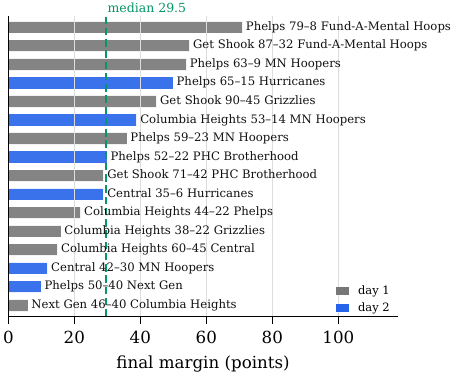}
\caption{The 16 published finals of the weekend, ordered by final margin, with teams and scores as the board publishes them.}
\label{fig:margins}
\end{figure}

The board gives the event a second class of output, the game results: \textbf{16 published finals}, 10 for day~1's 15 represented games and 6 for day~2's 12 (Figure~\ref{fig:board}); 16 of 28 scheduled games (57\%) and 16 of 27 operationally represented games (59\%) have a final, and 11 represented games have none. The 16 entries name 16 distinct matchups, matched to represented games by day, court and slot as the board records them; the coverage figures inherit that mapping. The weekend's 16 published finals and 25 captured sheet photographs give an aggregate ratio of 0.64 finals per photograph; photographs and games need not correspond one to one, so the ratio describes this weekend's capture practice.

Publication of the record reached into the measured day. Five of day~2's six finals carry recorded publication times: two precede the 15:00 session cutoff (14:22 and 14:38), three follow it at 16:50, and one is untimed, so between two and three of the six were available before the cutoff; the complete weekend board was thus available only after the cutoff. On day~1, nine finals were in the published record by that evening, when the day-1 film closed on a scores board (authors' records, approximate); the tenth was published during the weekend, and the board with all 16 published finals closes the weekend film (below).

The board's contents are reported as published: a median final margin of 29.5 points (range 6--71, with two games decided by ten points or fewer), 1,349 points across the 16 finals, and finals on every slot and every court of the weekend (by court 5, 4 and 7; by slot 3, 4, 3, 3 and 3 from 10\,AM; Figures~\ref{fig:board} and~\ref{fig:margins}). Slots, courts and day attribution are as the board records them (the days did not follow the pre-published schedule exactly; Section~\ref{sec:clips}), and the sheet-to-board correspondence was not independently audited.

\label{sec:films}%
The two recap films sit on the next horizons out, reported at the level a viewer of the public films sees. By the authors' approximate records, a 76-second film of day~1, set to music and spanning four of its games with 20 plays, three slow-motion replays and a closing scores board, was public that evening, and a combined weekend film followed within hours of the weekend's last stream: 76 seconds, opening on a three-clip cold open, then a twelve-clip grid wall spanning twelve day-2 games and six game blocks with 18 plays, with no slow-motion replays, closing on the board of all 16 published finals; the film shows distinct plays identified on screen with day-2 games, while the closing board covers both days. The wall's twelve-game count is read from the film's visible labels and is one more than the eleven games whose pages carry clips; the correspondence between film games and page games was not audited, so the page ledger of Table~\ref{tab:pages} is complete for pages rather than for every public clip appearance. Film go-live times come from the authors' approximate records and sit outside the measured claims of Sections~\ref{sec:clips} and~\ref{sec:rates}; the on-screen structure is read from the public films.

\subsection{Rate analysis}
\label{sec:rates}

\begin{table}[t]
\centering\small
\caption{Output rates, with derivations. The clip and lag rows are day~2 (the day with the full highlight publication ledger); the finals rows are the weekend. Clip rates are output density over the represented schedule, not sustained processing throughput.}
\label{tab:rates}
\footnotesize
\setlength{\tabcolsep}{3pt}
\begin{tabular}{lrl}
\toprule
rate & value & derivation \\
\midrule
clips per represented game-hour & 24.4 & $293 / 12$ slots \\
clip min.\ per game-hour & 2.4 & $28.4 / 12$ \\
scheduled games represented & 92\% & $12 / 13$ \\
scheduled games with clips & 85\% & $11 / 13$ \\
represented games with clips & 92\% & $11 / 12$ \\
lag median, sets & 77 min & $n{=}12$ pages \\
lag median, distinct games & 78 min & $n{=}11$, first set \\
lag after the opening slot & 30--105 min & $n{=}10$ sets \\
sets within 60/90/120 min & 2/8/10 & of 12, lag $\le$ cut \\
games' first set in 60/90/120 & 2/7/9 & of 13 scheduled \\
timed sets before cutoff & 12 of 12 & 14:45 $<$ 15:00 \\
\midrule
finals per sheet photograph & 0.64 & $16 / 25$ \\
scheduled games with a final & 57\% & $16 / 28$ \\
represented games with a final & 59\% & $16 / 27$ ($15{+}12$) \\
day-2 finals recorded pre-cutoff & 2 of 6 & 3 after; 1 untimed \\
\bottomrule
\end{tabular}
\end{table}

Table~\ref{tab:rates} collects the output rates, each with its numerator and denominator; read with Tables~\ref{tab:classes} and~\ref{tab:pages}, it is the deployment's output-side summary. Day~1 measured playlist-side media advancement; this table measures what day~2 shipped, as density figures over one day's schedule rather than sustained-throughput measurements.

\section{Discussion}
\label{sec:discussion}

\textbf{Partial delivery is a distinct operating state.} Day~1 exhibited sustained partial playlist advancement despite high binary liveness. Playlists listed new video every few seconds, and the three continuing identifiers approached or exceeded real-time advancement minutes later, during the ramp-down. Between ``up'' and ``down'' there was a stable state, held for over an hour, in which playlists advanced at about half of real time. Binary liveness alone conceals the magnitude of under-advancement; windowed continuity at a higher threshold exposes it, and DMR does with one number per stream-minute.

\textbf{Gap structure distinguishes forms of partial advancement.} The same DMR could come from one long outage or a thousand short gaps. On day~1 it was the latter: gaps of a few seconds, with a 99th percentile of 9\,s. That structure is why binary liveness stayed near 100\%, and the short gaps and their limited observed alignment are why the union of a court's streams has much shorter gaps, since short gaps on two streams seldom overlap even when the streams share a constraint. A deployment with the same DMR and long simultaneous outages would gain far less from a second camera. Reporting gap occupancy with DMR separates the two cases.

\textbf{Cameras as complementary arrival processes.} Multiple cameras are normally justified by viewing angle. Here the streams of a court also behaved as partially complementary arrival processes over a shared delivery environment whose behavior is consistent with a common constraint. For viewing, selection between cameras could follow delivery as well as content. For recording and analysis, video from several cameras could in principle be combined to hold more of a game than one stream does, but our logs cannot say how much: that needs capture timestamps carried through the delivery path, the single change that would most improve what can be measured.

\textbf{The layer above availability is measurable without disclosure.} Every output-side number in this paper comes from playlist traces, an operation log, publication records, the public pages and films, with film timing and the weekend photograph count from the authors' records, and none of it required knowing how the production system works. The reporting conventions that make the numbers checkable are the paper's method: a stated observation unit (game, page or publication set); a stated exposure denominator (scheduled games, represented games or span-hours); stated timestamp semantics (here, system-recorded public availability); a public reference time (the scheduled slot start) and a named session cutoff; explicit missingness (the absent page, the zero-clip page, the untimed final); delivery metrics underneath, with their aggregation and sampling limits; and a declared verification boundary between vendor-recorded and independently observed outcomes. Table~\ref{tab:pages} is the resulting ledger printed in full, and it permits independent recalculation of the highlight counts, scheduled-start lags and schedule-based publication rates; the delivery results are traceable to retained records but are not reproducible from the paper alone, and independent verification would need external polling. Anchoring on the published schedule and defining session-level NRT against a named scheduled cutoff completes the convention: its inputs are recorded quantities, no recorded game clock is needed, and read with the fixed-threshold lag profile of Table~\ref{tab:rates} it is a checkable reporting convention for deployments with a published session schedule. On day~2 the highlight sets preceded the cutoff while the finals and the films completed on longer horizons, a difference the convention makes visible. Under these conventions a vendor can demonstrate capability, in volume, latency, coverage of the published record and form factor, while the method stays closed.

\textbf{Reporting recommendation.} For the delivery layer of a live multi-camera deployment we suggest reporting, alongside liveness: DMR per stream and its distribution; arrival-gap percentiles and gap occupancy at thresholds set between polling steps; windowed continuity at more than one $\tau$; the cumulative-deficit trajectory; union arrival-gap statistics for a court's streams with a rotation null, and separately defined oracle volume shares such as $S$, since media-time DMR does not aggregate across overlapping cameras without double counting; a per-identifier ledger with conditional and scheduled populations; and the same statistics at reduced concurrency as the reference. These statistics can be computed from playlist observations, with stream-to-court mappings and scheduled exposure supplied where required. For the highlights layer we suggest the output-side set above: the full per-page ledger, rates with named numerators and denominators, latency against a public anchor, and a named session cutoff. An external replication of the timing claims would poll the public pages directly; capture timestamps carried through the delivery path would most extend the delivery-side analysis, and clip-quality ground truth and viewer studies are the natural next step. The study covers one weekend at one venue on one platform, and the protocol is intended for deployments that expose comparable segmented-media playlists and publication records.

\section{Conclusion}
\label{sec:conclusion}

At a real youth sports event, the live playlists of phone cameras on three courts listed new video in 99.3\% of ten-second windows inside their listing spans while advancing at 0.49 of real time; the shortfall was spread across frequent short gaps and smaller arrivals and was not recovered within the trace, the three continuing streams reached real time within minutes as concurrent listings fell, and long arrival gaps seldom coincided across the streams of a court, though more often than rotated copies of the same traces would give. One day later, under a revised rig whose camera streams advanced at a median logger-reported ratio of 1.00 within observed spans, the deployment met the session-level near-real-time highlights criterion for 11 of 13 scheduled games, on public pages representing 12, with first recorded sets within 90 minutes of scheduled start for seven; all 12 nonempty page sets had system-recorded public-availability times before the 15:00 cutoff, at a median of 77 minutes from slot start, and their publication records contain 293 branded clip instances, each in landscape and portrait. Separately, a public board carried 16 published finals for the weekend from the league's courtside scoresheets, and recap films followed, the second closing on all 16 within the weekend. Availability is not delivery, and delivery is not the product. Delivered Media Ratio, gap occupancy, the cumulative-deficit trajectory and court-level continuity exposed the first difference from playlist logs alone; the per-page ledger, output rates and a named session cutoff exposed the second from publication records and public pages, with the production method closed throughout. We propose that both reporting sets be adopted for live video deployments alongside availability.

\section*{Statements}

\noindent\textbf{Ethics.} The footage shows minors at a league event that was streamed publicly by arrangement with the league. This paper reports aggregate delivery measurements, output counts and published finals; no player and no venue is named\ifshowframes, and the frames in Figure~\ref{fig:frames} are blurred over all people\fi. Team names and final scores appear exactly as the league's public board publishes them, and nothing is reported from the scorekeeper sheets beyond those finals.
\textbf{Data availability.} The complete per-page highlight ledger appears as Table~\ref{tab:pages}; the public pages, board and films are the published artifacts. The underlying operational records are proprietary and available on request at \texttt{support@sportsvision.ai}.
\textbf{Competing interests.} The authors are employees of Sports Vision, Inc., which operates the streaming service and production system studied.
\textbf{Use of AI tools.} AI tools were used in data processing and in preparing the manuscript; the authors reviewed all content.

{\footnotesize
\bibliographystyle{unsrtnat}
\bibliography{refs}
}
\end{document}